\pdfoutput=1
\documentclass[conference]{IEEEtran}
\IEEEoverridecommandlockouts

\usepackage[nocompress]{cite}
\usepackage{amsmath,amssymb,amsfonts}
\usepackage{graphicx}
\usepackage{textcomp}
\usepackage{xcolor}
\usepackage{booktabs}
\usepackage{array}
\usepackage{microtype}
\usepackage{tikz}
\usetikzlibrary{arrows.meta,positioning,shapes.geometric,fit,backgrounds}
\usepackage[colorlinks=true,linkcolor=black,citecolor=black,urlcolor=blue!70!black]{hyperref}

\newcommand{\tf}{\href{https://www.trackingface.com}{TrackingFace}}
\newcommand{\tfbold}{\href{https://www.trackingface.com}{\textbf{TrackingFace}}}
\newcommand{\tfurl}{\href{https://www.trackingface.com}{\texttt{trackingface.com}}}

\def\BibTeX{{\rm B\kern-.05em{\sc i\kern-.025em b}\kern-.08em
    T\kern-.1667em\lower.7ex\hbox{E}\kern-.125emX}}

\begin{document}

\title{Transforming Commodity IP Cameras into Smart Biometric Vision Nodes: A Production Hybrid Edge--Cloud Architecture for Real-Time Face Recognition}

\author{
\IEEEauthorblockN{Naqcho Ali Mehdi}
\IEEEauthorblockA{\textit{Department of AI} \\
\textit{Karachi School of Business \& Leadership} \\
Karachi, Pakistan \\
\href{mailto:ali.naqcho@ksbl.edu.pk}{ali.naqcho@ksbl.edu.pk} \\
\href{https://www.trackingface.com}{https://www.trackingface.com}}
\and
\IEEEauthorblockN{Amir Ali Drigh}
\IEEEauthorblockA{\textit{NED University of Engineering and Technology} \\
Karachi, Pakistan}
}

\maketitle

\begin{abstract}
Millions of commodity closed-circuit television (CCTV) and Internet Protocol (IP) cameras deployed across schools, enterprises, hospitals, industrial sites, retail stores, and residential campuses remain passive forensic recorders, whereas dedicated biometric terminals require costly hardware replacement and introduce entry bottlenecks. This paper presents \tfbold{} (\tfurl), a deployed commercial vision platform that transforms ordinary IP/CCTV cameras into intelligent, privacy-preserving facial recognition and anti-spoofing nodes using standard edge PCs. TrackingFace introduces a \textbf{three-mode hybrid edge--cloud architecture} that executes \textbf{CPU-optimized local neural recognition models in parallel with AWS cloud face recognition}. On the edge, each camera feed runs an isolated detector (SCRFD-10G or YuNet), a configurable Gate Detection Zone (ROI), 5-point affine facial alignment ($112\times 112$), crowd-safe margin clamping, pose-aware multi-object tracking with best-shot selection, and a four-layer Presentation Attack Detection (PAD) gate combining handheld-spoof geometry, a self-unlocking static poster tracker, MiniFASNet~V2 neural liveness, and passive biological skin-chrominance analysis. For local matching, selective Conv-only static INT8 quantization of AdaFace IR-101 delivers a $\sim 9\times$ CPU speedup ($\sim 55$--$65$~ms vs.\ $\sim 500$~ms FP32) with cosine drift $\le 0.013$, alongside commercial-safe Apache-2.0 OpenCV SFace. A live \textbf{Dual Shadow Benchmark Mode} evaluates local accuracy and latency side-by-side against AWS cloud face recognition prior to zero-cloud-cost edge cutover. Production safeguards---including Top-1 vs.\ Top-2 ambiguity rejection, multi-pose enrollment validation, cryptographic hardware-bound terminal authentication, offline timestamp-preserving queues, and ephemeral download-and-delete snapshots---demonstrate operational readiness far beyond laboratory prototypes. Finally, we demonstrate how this smart-IP-camera framework generalizes beyond campus attendance to enterprise access control, healthcare safety, industrial mustering, smart retail, and residential security.
\end{abstract}


\section{Introduction}

Standard Real-Time Streaming Protocol (RTSP) IP and CCTV cameras are already installed at the entrances, corridors, and perimeters of schools, corporate offices, hospitals, warehouses, retail stores, and gated residential communities worldwide. Despite their ubiquity, the vast majority of these cameras act solely as passive video recorders reviewed manually only after an incident occurs. Organizations seeking automated identity verification typically purchase dedicated wall-mounted biometric kiosks, fingerprint scanners, or RFID turnstiles. These specialized appliances require significant capital expenditure, discard existing surveillance infrastructure, and force people into single-file queues that break down during high-throughput peak arrival windows.

Conversely, naively streaming raw CCTV video to cloud analytics endpoints introduces prohibitive recurring per-frame inference costs, high bandwidth utilization, and total failure during intermittent internet outages~\cite{shi2016edge}. Purely local edge models, on the other hand, frequently suffer in uncontrolled outdoor and gateway environments due to small distant faces, harsh backlighting, motion blur, printed or smartphone spoofing attacks~\cite{yu2023deep}, and lookalike false positives---often without any ground-truth mechanism to verify model accuracy before full cutover.

This paper presents \tfbold{} (\tfurl), a deployed commercial software platform (production release \texttt{v2.2.x}) built to bridge this gap by turning ordinary, commodity IP/CCTV cameras into smart, autonomous biometric vision nodes. Rather than an offline research prototype, TrackingFace is an end-to-end production system comprising:
\begin{enumerate}
    \item A native Windows \textbf{Edge Gate Unit Controller} capable of simultaneously ingesting up to four standard RTSP IP or USB camera streams on a commodity CPU-only workstation;
    \item A multi-tenant serverless cloud backend integrating \textbf{AWS cloud face recognition} in parallel with edge-side local neural verification;
    \item A Next.js web administration portal for enrollment, gate telemetry, human-in-the-loop audit, and role-based analytics; and
    \item A cross-platform React Native mobile application supporting multi-child family accounts and real-time ephemeral snapshot notifications.
\end{enumerate}

The primary technical contributions of this work are summarized as follows:
\begin{itemize}
    \item \textbf{Three-Mode Hybrid Parallel Recognition:} A runtime-switchable architecture (\textit{Cloud}, \textit{Dual Shadow Benchmark}, and \textit{Local Edge}) that executes local ONNX recognition models in parallel with AWS cloud face recognition, enabling risk-free live accuracy benchmarking before migrating to zero-cloud-cost local autonomy.
    \item \textbf{Distant-CCTV Edge Vision Pipeline:} Per-camera isolated detector instances~\cite{guo2022scrfd,wu2023yunet}, pre-detection Gate Detection Zone (ROI) cropping, 5-point landmark pose filtering~\cite{deng2020retinaface}, crowd-safe 20\% margin clamping, lazy JPEG encoding, and pose-aware multi-object tracking~\cite{bewley2016simple} with best-shot selection.
    \item \textbf{Selective Conv-Only Static INT8 Quantization:} A practical quantization strategy for AdaFace IR-101 that restricts INT8 precision to convolutional layers, achieving $\sim 9\times$ faster CPU inference ($\sim 55$--$65$~ms) while bounding cosine similarity drift to $\le 0.013$.
    \item \textbf{Four-Layer Real-Time Anti-Spoofing (PAD):} A layered liveness defense combining handheld-spoof geometry, a self-unlocking static poster tracker, MiniFASNet~V2 deep classification, and passive chrominance/bezel checks engineered to minimize false rejections near real doorways.
    \item \textbf{Production Hardening and Cross-Domain Generalization:} End-to-end identity integrity guards, cryptographic hardware-bound terminal authentication, offline timestamp preservation, zero-retention snapshots, and architectural blueprints spanning six smart-IP-camera verticals beyond attendance.
\end{itemize}

\section{System Architecture}

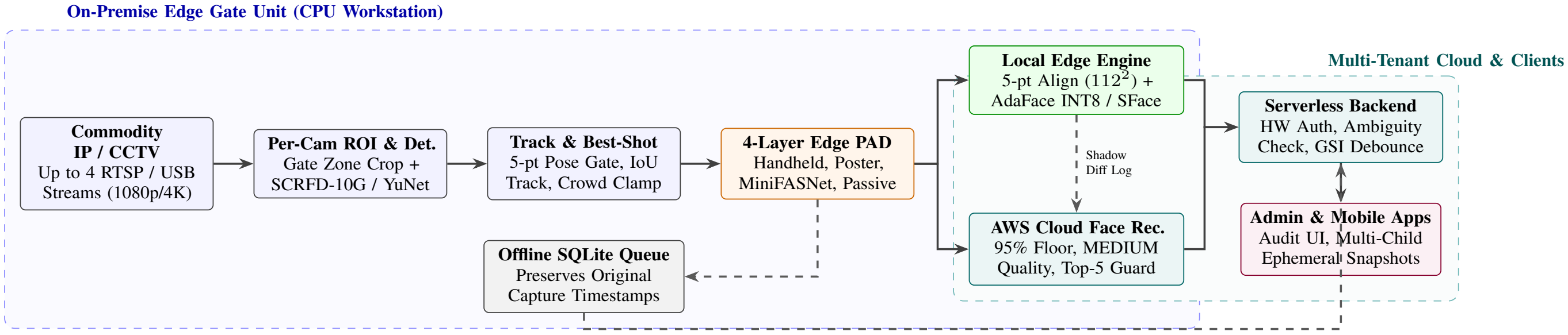
\begin{figure*}[t]
\centering
\resizebox{\textwidth}{!}{%
\begin{tikzpicture}[
    node distance=0.45cm and 0.55cm,
    box/.style={rectangle, draw=black!75, rounded corners=2pt, fill=blue!5, text width=2.45cm, align=center, font=\scriptsize, minimum height=0.88cm, inner sep=3pt},
    padbox/.style={rectangle, draw=orange!80!black, rounded corners=2pt, fill=orange!8, text width=2.45cm, align=center, font=\scriptsize, minimum height=0.88cm, inner sep=3pt},
    cloudbox/.style={rectangle, draw=teal!80!black, rounded corners=2pt, fill=teal!8, text width=2.75cm, align=center, font=\scriptsize, minimum height=0.88cm, inner sep=3pt},
    localbox/.style={rectangle, draw=green!55!black, rounded corners=2pt, fill=green!8, text width=2.75cm, align=center, font=\scriptsize, minimum height=0.88cm, inner sep=3pt},
    appbox/.style={rectangle, draw=purple!70!black, rounded corners=2pt, fill=purple!6, text width=2.55cm, align=center, font=\scriptsize, minimum height=0.78cm, inner sep=3pt},
    arrow/.style={-{Stealth[length=2mm]}, thick, draw=black!75},
    darrow/.style={-{Stealth[length=2mm]}, thick, dashed, draw=black!65}
]
\node[box] (cam) {\textbf{Commodity IP / CCTV}\\Up to 4 RTSP / USB\\Streams (1080p/4K)};
\node[box, right=of cam] (det) {\textbf{Per-Cam ROI \& Det.}\\Gate Zone Crop +\\SCRFD-10G / YuNet};
\node[box, right=of det] (trk) {\textbf{Track \& Best-Shot}\\5-pt Pose Gate, IoU\\Track, Crowd Clamp};
\node[padbox, right=of trk] (pad) {\textbf{4-Layer Edge PAD}\\Handheld, Poster,\\MiniFASNet, Passive};

\node[localbox, above right=0.18cm and 0.75cm of pad] (loc) {\textbf{Local Edge Engine}\\5-pt Align ($112^2$) +\\AdaFace INT8 / SFace};
\node[cloudbox, below right=0.18cm and 0.75cm of pad] (cld) {\textbf{AWS Cloud Face Rec.}\\95\% Floor, MEDIUM\\Quality, Top-5 Guard};

\node[cloudbox, right=0.75cm of loc, yshift=-0.65cm, text width=2.6cm] (api) {\textbf{Serverless Backend}\\HW Auth, Ambiguity\\Check, GSI Debounce};
\node[appbox, below=0.55cm of api] (clients) {\textbf{Admin \& Mobile Apps}\\Audit UI, Multi-Child\\Ephemeral Snapshots};

\node[box, below=0.55cm of trk, fill=gray!10, text width=2.55cm] (sql) {\textbf{Offline SQLite Queue}\\Preserves Original\\Capture Timestamps};

\draw[arrow] (cam) -- (det);
\draw[arrow] (det) -- (trk);
\draw[arrow] (trk) -- (pad);
\draw[arrow] (pad.east) -- ++(0.32,0) |- (loc.west);
\draw[arrow] (pad.east) -- ++(0.32,0) |- (cld.west);
\draw[arrow] (loc.east) -- ++(0.28,0) |- (api.west);
\draw[arrow] (cld.east) -- ++(0.28,0) |- (api.west);
\draw[darrow] (loc) -- node[right, font=\tiny, align=left] {Shadow\\Diff Log} (cld);
\draw[arrow] (api) -- (clients);
\draw[darrow] (pad.south) |- (sql.east);
\draw[darrow] (sql.south) -- ++(0,-0.22) -| (api.south);

\begin{scope}[on background layer]
    \node[draw=blue!45, dashed, rounded corners=4pt, fill=blue!2, fit=(cam)(det)(trk)(pad)(loc)(sql), inner sep=6pt, label={[font=\scriptsize\bfseries, text=blue!65!black]above left:On-Premise Edge Gate Unit (CPU Workstation)}] {};
    \node[draw=teal!55, dashed, rounded corners=4pt, fill=teal!2, fit=(cld)(api)(clients), inner sep=6pt, label={[font=\scriptsize\bfseries, text=teal!65!black]above right:Multi-Tenant Cloud \& Clients}] {};
\end{scope}
\end{tikzpicture}
}%
\caption{TrackingFace hybrid edge--cloud architecture. Commodity IP/CCTV feeds are processed locally through per-camera ROI cropping, face detection, multi-object tracking, and four-layer anti-spoofing, then routed into parallel Local Edge recognition and AWS cloud face recognition (Cloud, Dual Shadow Benchmark, or Local Edge modes) with offline SQLite resilience.}
\label{fig:architecture}
\end{figure*}

TrackingFace partitions latency-sensitive, bandwidth-heavy computer vision onto an on-premise Edge Gate Unit while delegating multi-tenant orchestration, alerting, long-term analytics, and optional cloud recognition to a serverless cloud backend. Fig.~\ref{fig:architecture} illustrates the complete end-to-end pipeline from commodity IP camera ingestion to hybrid recognition and client notification.

\subsection{Edge Gate Unit and Gate Detection Zone (ROI)}
Each Edge Gate Unit connects to up to four concurrent RTSP IP or USB cameras. Early multi-camera deployments revealed subtle concurrency hazards when camera threads shared a single detector object and mutex. TrackingFace resolves this by allocating an isolated \texttt{FaceDetector} instance and per-camera synchronization lock for every stream, eliminating cross-camera lock contention and ensuring deterministic frame processing.

A core challenge in repurposing existing 1080p/4K CCTV cameras mounted 5--15~m away from a doorway is effective face resolution. Downscaling an entire 16:9 wide-angle scene to a $640\times 640$ detector input shrinks distant subjects to fewer than 35~pixels wide. TrackingFace mitigates this with a per-camera percentage-based \textbf{Gate Detection Zone (ROI)} configurable in the desktop UI. Cropping the frame to the active doorway polygon \textit{prior} to detector invocation concentrates neural input pixels onto approaching subjects, boosts distant recall, and completely ignores bystanders walking outside the gate.

\subsection{Multi-Detector Support and 5-Landmark Pose Filtering}
TrackingFace supports hot-swappable edge face detectors:
\begin{itemize}
    \item \textbf{SCRFD-10G~\cite{guo2022scrfd}} (default): A high-recall, lightweight single-stage detector tailored for distant 5--15~m CCTV surveillance feeds;
    \item \textbf{YuNet~\cite{wu2023yunet}}: Ultra-fast ($\sim 5$~ms on CPU) detector ideal for close-range entryways and low-power edge mini-PCs; and
    \item \textbf{DNN-SSD / Haar Cascade~\cite{viola2001rapid}:} Automatic fallback layers for legacy or resource-constrained hosts.
\end{itemize}

Following five-landmark face localization principles~\cite{deng2020retinaface}, both SCRFD-10G and YuNet regress five facial landmarks: left eye $(x_{\text{le}}, y_{\text{le}})$, right eye $(x_{\text{re}}, y_{\text{re}})$, nose tip $(x_{\text{nose}}, y_{\text{nose}})$, and mouth corners. During live gate capture, steep head rolls and extreme side-profiles severely degrade recognition accuracy and increase false-positive rates. TrackingFace filters live detections using landmark geometry:
\begin{equation}
\text{eye\_dx} = |x_{\text{re}} - x_{\text{le}}|, \quad
\text{eye\_dy} = |y_{\text{re}} - y_{\text{le}}|,
\label{eq:eye}
\end{equation}
\begin{equation}
\text{yaw\_ratio} = \frac{\left|x_{\text{nose}} - \frac{x_{\text{le}} + x_{\text{re}}}{2}\right|}{\max(\text{eye\_dx}, 1)}.
\label{eq:yaw}
\end{equation}
Live detections are rejected if $\text{eye\_dx} < 0.22w$ (where $w$ is face bounding-box width), $\text{eye\_dy} > 0.70\,\text{eye\_dx}$, or $\text{yaw\_ratio} > 0.50$. Critically, during \textit{identity enrollment}, deliberate non-frontal poses (left, right, up, and down views) are preserved rather than discarded, yielding rich multi-pose templates that improve real-world recall at angled CCTV installations.

\subsection{Quality Gates and Crowd-Safe Margin Clamping}
Every candidate face crop passes four deterministic edge quality gates before tracking or recognition:
\begin{enumerate}
    \item \textbf{Minimum Unpadded Face Size:} Enforces $\min(w, h) \ge 75$~px (default 80~px) on the raw face box before padding.
    \item \textbf{Crowd-Safe Margin Clamping:} Adds 20\% contextual padding around the face for downstream alignment, but dynamically clamps the expanded box against all other detected bounding boxes in the same frame so adjacent faces in dense crowds never bleed into the target crop.
    \item \textbf{Sharpness and Exposure:} Rejects motion-blurred or severely under/over-exposed crops using Laplacian variance ($\text{Var}(\nabla^2 I) \ge 35.0$, tuned empirically for 720p/1080p webcams and RTSP feeds) and mean luminance ($25 \le \mu \le 245$).
    \item \textbf{Deep-Copied Lazy Encoding:} Crops are deep-copied to prevent OpenCV buffer mutation across threads, and JPEG serialization is deferred lazily until a track actually wins submission, saving CPU cycles on skipped frames.
\end{enumerate}

\subsection{Multi-Object Tracking and Best-Shot Selection}
Rather than recognizing every raw video frame, \texttt{FaceTrackManager} associates detections across consecutive frames using combined Intersection-over-Union (IoU) and normalized centroid distance, inspired by lightweight online tracking~\cite{bewley2016simple}. For each active track, a composite frame quality score $Q_t$ weights face resolution, Laplacian sharpness, frontal pose symmetry, and detector confidence:
\begin{equation}
Q_t = w_s \hat{S}_t + w_b \hat{B}_t + w_p \hat{P}_t + w_c \hat{C}_t,
\label{eq:quality}
\end{equation}
where $\hat{S}_t$, $\hat{B}_t$, $\hat{P}_t$, and $\hat{C}_t$ denote normalized size, blur sharpness, pose frontality, and detector confidence, respectively. Over a 0.55~s burst window (requiring $\ge 2$ stable live frames, or triggering an immediate fast-path when $Q_t \ge 88$), the tracker emits only the single highest-scoring \textit{best-shot} crop as the subject walks toward the camera. A 30~s per-track cooldown prevents redundant cloud or local submissions while the same individual lingers near the gate.

\section{Four-Layer Presentation Attack Detection (PAD)}

Unattended CCTV gates are vulnerable to presentation attacks using printed photographs, wall-mounted posters, and smartphone screen replays~\cite{yu2023deep}. Conversely, overly aggressive anti-spoofing heuristics frequently reject legitimate subjects standing next to rectangular metal doorways or window frames. TrackingFace implements a four-layer local PAD pipeline summarized in Table~\ref{tab:pad}.

\begin{table}[t]
\centering
\caption{Four-Layer Real-Time Edge Anti-Spoofing (PAD) Pipeline}
\label{tab:pad}
\setlength{\tabcolsep}{3.5pt}
\resizebox{\columnwidth}{!}{%
\begin{tabular}{@{}clll@{}}
\toprule
\textbf{L} & \textbf{Mechanism} & \textbf{Target Attack} & \textbf{Key Safeguard} \\
\midrule
1 & Multi-Face Geometry & Handheld phone/photo & IoU $> 0.15$ \& chin check \\
2 & Static Poster Tracker & Wall posters / stands & $32\times 32$ energy + auto-unlock \\
3 & MiniFASNet V2~\cite{minifasnet2020} & Print \& replay & $2.7\times$ context ($80\times 80$) \\
4 & Passive Bio \& Bezel & Low-res screens & Paired H+V bezel guard \\
\bottomrule
\end{tabular}%
}
\end{table}

\begin{enumerate}
    \item \textbf{Multi-Face Handheld Attack Detector:} Evaluates spatial relationships across all faces in a frame, flagging nested or overlapping detections ($\text{IoU} > 0.15$), anomalous relative scale disparities, and secondary faces positioned directly beneath a subject's chin (typical of a person holding a smartphone or printed photograph toward the camera).
    \item \textbf{Spatial-Temporal Static Poster Tracker:} Normalizes tracked face crops to $32\times 32$ grayscale patches to measure inter-frame pixel motion energy and centroid drift robustly even under 1~px detector bounding-box jitter. Motionless faces (e.g., posters or ID banners in the background) are suppressed. Crucially, the tracker is \textit{self-unlocking}: if real subject movement resumes---or if a stationary person standing still at a gate achieves both MiniFASNet~V2 liveness $\ge 0.95$ and passing passive texture scores---the track is immediately unlocked rather than permanently blocked.
    \item \textbf{MiniFASNet V2 Deep Neural Liveness~\cite{minifasnet2020}:} Executed via ONNX Runtime~\cite{onnxruntime} on a $2.7\times$ expanded context crop resized to $80\times 80$ to capture paper edges, moir\'e patterns, specular reflections, and depth cues distinguishing genuine faces from 2D print and screen replays.
    \item \textbf{Passive Biological Chrominance and Bezel Analyzer:} Building on color-texture face anti-spoofing~\cite{boulkenafet2016face}, this stage fuses six lightweight image forensics cues: YCrCb biological skin chrominance ($Cr - Cb$), circular HSV hue consistency, LED screen blue-channel backlight ratio, Local Binary Pattern (LBP) Shannon entropy, Sobel gradient variance, and \textit{paired} horizontal-plus-vertical bezel edge geometry. Requiring paired orthogonal edges eliminates false spoof rejections caused by single vertical doorway jambs behind genuine users.
\end{enumerate}

\section{Hybrid Parallel Edge--Cloud Recognition}

A defining architectural property of TrackingFace is its ability to run \textbf{local CPU-based neural recognition models in parallel with AWS cloud face recognition} through a clean abstraction layer that does not expose third-party vendor branding in the operator interface. Gate units switch dynamically among three operating modes:

\begin{itemize}
    \item \textbf{Cloud Mode:} Routes best-shot crops to \textbf{AWS cloud face recognition} configured with a $95\%$ default similarity floor (operator-tunable between $85\%$ and $99\%$), \texttt{MEDIUM} quality filtering, and Top-5 candidate retrieval.
    \item \textbf{Dual Shadow Benchmark Mode:} Executes local edge recognition \textbf{in parallel with AWS cloud face recognition} on every live gate event. Live attendance and access decisions remain governed by the cloud response, while the edge engine logs side-by-side agreement rates, disagreement diagnostics, and comparative inference latencies. Operators obtain empirical proof of local accuracy on their exact cameras and lighting before switching modes.
    \item \textbf{Local Edge Mode:} Performs 100\% on-device face matching on the edge CPU and transmits only verified identity claims (and optional ephemeral snapshots) to the backend, reducing recurring per-scan cloud AI inference cost to zero. If local recognition cannot confidently verify an event and fallback is enabled, events are transparently tagged as \texttt{[CLOUD FALLBACK]} in telemetry.
\end{itemize}

\begin{table}[t]
\centering
\caption{Local Edge Recognition Models Supported in TrackingFace}
\label{tab:models}
\setlength{\tabcolsep}{4pt}
\resizebox{\columnwidth}{!}{%
\begin{tabular}{@{}lccc@{}}
\toprule
\textbf{Model Backbone} & \textbf{Dim} & \textbf{CPU Latency} & \textbf{Deployment Profile} \\
\midrule
AdaFace IR-101 (INT8) & 512 & $\sim$55--65 ms & Conv-only INT8 ($\sim 9\times$ speedup) \\
AdaFace IR-101 (FP32) & 512 & $\sim$500 ms & Full-precision reference \\
ArcFace R50 / R100 & 512 & $\sim$35--110 ms & Drop-in ONNX support \\
OpenCV SFace & 128 & $\sim$15--60 ms & Apache-2.0 commercial-safe \\
\bottomrule
\end{tabular}%
}
\end{table}

\subsection{5-Point Canonical Alignment and Selective INT8 Quantization}
Before embedding extraction, every face crop is aligned to a canonical $112\times 112$ reference coordinate frame using similarity warping (\texttt{cv2.estimateAffinePartial2D}, pipeline version \texttt{aligned5pt\_v2}) derived from the five detected facial landmarks.

Building on deep metric face embeddings~\cite{schroff2015facenet}, TrackingFace supports AdaFace IR-101~\cite{kim2022adaface} (quality-adaptive margin specifically effective on low-resolution CCTV imagery), ArcFace R50/R100~\cite{deng2019arcface}, and Apache-2.0 licensed OpenCV SFace~\cite{zhong2021sface} (Table~\ref{tab:models}). On a 12-thread commodity workstation CPU without a discrete GPU, full-precision FP32 AdaFace IR-101 requires $\sim 500$~ms per face, which creates backlog under multi-camera peak traffic. However, naive full-network static INT8 quantization~\cite{jacob2018quantization} degraded embedding fidelity substantially, causing cosine similarity against FP32 reference vectors to drift down to $\sim 0.85$.

By restricting static INT8 quantization strictly to convolutional (\texttt{Conv}) operators while keeping input preprocessing, Batch Normalization, PReLU activations, and final embedding projection layers in FP32, TrackingFace achieves:
\begin{itemize}
    \item A $\sim 9\times$ CPU inference speedup ($\sim 55$--$65$~ms per face on 12 CPU threads); and
    \item Maximum cosine similarity drift $\le 0.013$ relative to FP32 reference embeddings, preserving match ranking integrity.
\end{itemize}
Vectorized matrix cosine similarity against thousands of enrolled gallery embeddings executes in $< 1$~ms using BLAS-backed NumPy operations.

\subsection{Ambiguity Margin Guard and Enrollment Integrity}
High-accuracy recognition in schools and enterprises requires defense against siblings, twins, and lookalike collisions. Both the cloud handler and local edge matcher aggregate the highest similarity score per distinct \texttt{user\_id} across Top-$K$ ($K=5$) candidates and enforce an ambiguity separation margin:
\begin{equation}
s_{(1)} \ge \tau \quad \land \quad \left( s_{(1)} - s_{(2)} \right) \ge \delta,
\label{eq:ambiguity}
\end{equation}
where $s_{(1)}$ and $s_{(2)}$ are the highest similarity scores of the top two \textit{distinct} identities, $\tau$ is the minimum acceptance threshold ($95\%$ default cloud), and $\delta$ is the ambiguity margin ($5.0\%$ in AWS cloud face recognition; $0.05$ cosine distance locally). Any near-tie violating~\eqref{eq:ambiguity} is rejected rather than silently misattributed.

To prevent gallery corruption at the source, the enrollment service enforces three strict invariants: (1)~multi-face group photographs ($>1$ face) are rejected, (2)~cross-identity collisions ($\ge 95\%$ similarity against an already-enrolled user) are blocked, and (3)~soft-deleting or deactivating a user immediately purges their face templates from both the cloud index and local vector store. A background \texttt{LocalSyncScheduler} synchronizes enrolled templates incrementally on startup, every 6~hours, and via 15-minute backoff retries using S3 ETag diffing in a non-blocking worker thread so live MJPEG camera streams never stall. An integrated calibration endpoint (\texttt{GET /api/engine/local-calibration}) computes live genuine-vs.-impostor similarity distributions from enrolled samples to guide per-site threshold tuning.

\section{Security, Privacy, and Operational Resilience}

Deploying biometric intelligence on commodity IP cameras requires strict architectural controls for security, data minimization, and network resilience:

\begin{itemize}
    \item \textbf{Cryptographic Hardware-Bound Terminal Authentication:} Each Edge Gate Unit authenticates every heartbeat and recognition payload using three bound credentials: \texttt{X-Unit-ID}, \texttt{X-Hardware-Fingerprint}, and a per-unit \texttt{X-API-Key}. The serverless backend enforces an \texttt{is\_trusted\_local\_unit} check before trusting Local Edge identity claims or offline timestamps, preventing spoofed API submissions.
    \item \textbf{Ephemeral Zero-Retention Snapshots:} When an arrival event occurs, the face snapshot is uploaded to S3 with a 1-hour presigned URL and pushed to authorized recipients (e.g., parents via the multi-child mobile app). Upon client download confirmation, the snapshot is immediately deleted from S3 and cleared from DynamoDB, minimizing biometric data retention.
    \item \textbf{Offline-First SQLite Queueing:} During internet outages, the Edge Gate Unit continues detecting, anti-spoofing, and matching locally (or buffering crops), persisting events in a local SQLite queue with their \textit{original capture timestamps}. Once connectivity returns, queued records drain in order so delayed uploads never trigger false late or absent flags.
    \item \textbf{Scalable GSI Debouncing:} Attendance deduplication queries DynamoDB directly via a dedicated \texttt{user\_id-date-index} Global Secondary Index rather than filtered table scans, avoiding DynamoDB's \texttt{Limit}-before-\texttt{FilterExpression} truncation bug as daily campus volume scales.
    \item \textbf{Human-in-the-Loop Auditability:} Administrators can inspect flagged or ambiguous detections and correct or reassign a misidentified record in one click through the web dashboard, closing the operational feedback loop.
    \item \textbf{Consent and Data Minimization:} All deployments operate on explicit institutional enrollment and opt-in policies, storing only mathematical face embeddings (with immediate purge on user removal) and avoiding long-term archival of raw gate imagery.
\end{itemize}

\section{Production Engineering Lessons and Evaluation}

Transitioning computer vision from curated benchmarks to daily production across real CCTV installations surfaced several subtle failure modes rarely reported in academic papers. Table~\ref{tab:lessons} summarizes key engineering issues resolved in TrackingFace \texttt{v2.2.x}.

\begin{table}[t]
\centering
\caption{Production Failure Modes Resolved in Live CCTV Deployments}
\label{tab:lessons}
\begin{tabular}{@{}p{2.45cm}p{5.65cm}@{}}
\toprule
\textbf{Production Issue} & \textbf{Root Cause \& Architectural Fix} \\
\midrule
Live stream freeze during vector sync & Blocking HTTP downloads ran inside the FastAPI \texttt{async} loop; moved to a background worker thread with per-detector locks and live progress polling. \\
\addlinespace[3pt]
Clear 720p webcams dropped as blurry & Laplacian threshold of 60 rejected sharp indoor feeds ($\sim 53.6$ variance); recalibrated to $\ge 35.0$ across RTSP/USB cameras. \\
\addlinespace[3pt]
Doorway frames flagged as screen bezels & Single vertical high-contrast edges triggered bezel checks; updated to require \textit{paired} horizontal+vertical borders. \\
\addlinespace[3pt]
Full INT8 AdaFace accuracy collapse & Quantizing PReLU/BN/projection drifted cosine to $\sim 0.85$; selective Conv-only static INT8 bounded drift to $\le 0.013$ at $\sim 9\times$ speedup. \\
\addlinespace[3pt]
Multi-camera detector lock contention & Shared detector instance stalled concurrent feeds; isolated \texttt{FaceDetector} instance + lock per camera stream. \\
\bottomrule
\end{tabular}
\end{table}

\subsection{Edge Latency Budget}
On a standard 12-thread x86\_64 workstation CPU (no discrete GPU), the end-to-end edge pipeline processes live RTSP video comfortably within real-time budgets: YuNet detection executes in $\sim 5$~ms (SCRFD-10G in $\sim 18$--$28$~ms on ROI-cropped frames), four-layer PAD executes in $< 12$~ms, selective INT8 AdaFace IR-101 extracts a 512-D embedding in $\sim 55$--$65$~ms (OpenCV SFace in $\sim 15$--$60$~ms), and vectorized cosine gallery search completes in $< 1$~ms. Because recognition executes only once per tracked subject's best-shot window rather than on every frame, a single commodity PC reliably sustains four simultaneous RTSP IP cameras during peak entry rushes.

\subsection{Shadow Benchmark Validation Methodology}
Before disabling cloud inference at a deployment site, operators run Dual Shadow Benchmark Mode over representative morning and afternoon arrival windows. The platform records: (1)~Top-1 identity agreement rate between local edge models and AWS cloud face recognition, (2)~false-accept and false-reject counts stratified by camera distance and illumination, and (3)~end-to-end local vs.\ cloud round-trip latency. Operators promote a gate to zero-cloud-cost Local Edge Mode only after empirical agreement exceeds site policy thresholds.

\section{Applications Beyond Attendance}

While school and campus attendance served as the initial commercial proving ground for TrackingFace, the core value proposition---upgrading passive RTSP IP/CCTV cameras into real-time, anti-spoofed, hybrid edge--cloud biometric vision nodes---applies directly to a broad spectrum of physical-world verticals (Table~\ref{tab:apps}).

\begin{table*}[t]
\centering
\caption{Smart IP Camera Application Verticals Enabled by the TrackingFace Architecture}
\label{tab:apps}
\begin{tabular}{@{}p{3.1cm}p{5.9cm}p{7.4cm}@{}}
\toprule
\textbf{Application Domain} & \textbf{Smart IP Camera Capabilities} & \textbf{Key TrackingFace Enablers} \\
\midrule
Education \& Campuses & Contactless high-throughput gate attendance, multi-child parent arrival alerts, unauthorized visitor detection. & Gate ROI, multi-object tracking, ephemeral snapshots, multi-child mobile notifications, offline SQLite queue. \\
\addlinespace[3pt]
Enterprise Access Control & Touchless shift check-in, tailgating awareness, restricted server-room and laboratory access auditing. & Local Edge zero-cloud-cost mode, hardware-bound unit auth, Top-5 ambiguity margin, 4-layer PAD. \\
\addlinespace[3pt]
Healthcare \& Elder Care & Dementia/Alzheimer's wandering alerts at hospital exits, maternity/NICU ward access verification, staff hygiene-zone logging. & Instant edge alerts without cloud latency, strict privacy via zero-retention snapshots, multi-camera tracking. \\
\addlinespace[3pt]
Industrial \& Construction & Certified heavy-machinery operator verification, restricted hazard-zone monitoring, automated emergency evacuation mustering. & Distant SCRFD-10G detection (5--15~m), offline resilience at remote job sites, real-time headcount reconciliation. \\
\addlinespace[3pt]
Smart Retail \& Hospitality & Opt-in VIP concierge greeting, loyalty recognition, back-of-house staff verification, repeat-offender loss-prevention alerts. & Dual Shadow Benchmark calibration, high-speed local CPU matching, cross-camera re-identification. \\
\addlinespace[3pt]
Residential \& Smart Cities & Gated community resident and domestic-staff verification, anti-spoofed lobby entry, opt-in missing-person search. & Reuse of existing compound CCTV, handheld/poster PAD defense, multi-tenant cloud orchestration. \\
\bottomrule
\end{tabular}
\end{table*}

\begin{enumerate}
    \item \textbf{Enterprise Access Control and Workforce Management:} Offices and R\&D facilities can eliminate badge-sharing (``buddy punching'') and touch-based fingerprint terminals by upgrading existing corridor IP cameras, operating in Local Edge Mode to keep biometric data strictly on-premise.
    \item \textbf{Healthcare and Assisted-Living Safety:} Hospitals and memory-care residences can deploy exit-facing smart IP cameras that immediately alert nursing stations if a wandering dementia patient approaches an unescorted doorway, or verify authorized personnel entering NICU and pharmacy zones.
    \item \textbf{Industrial Safety and Emergency Mustering:} Construction sites, refineries, and factories can confirm that only certified operators enter high-voltage or heavy-machinery zones and automatically reconcile live evacuation muster headcounts during emergencies, even if site internet connectivity is severed.
    \item \textbf{Smart Retail and Hospitality:} Hotels and retail flagship stores can run opt-in VIP arrival notifications for concierge teams, verify back-office staff access, and trigger real-time security alerts for repeat organized-retail-crime offenders.
    \item \textbf{Residential Compounds and Smart-City Perimeters:} Gated communities and apartment complexes can upgrade existing perimeter CCTV feeds to distinguish residents, registered domestic staff, and unverified visitors without installing new turnstile hardware.
\end{enumerate}

\section{Conclusion and Future Work}

\tf{} (\tfurl) demonstrates that millions of ordinary, already-installed IP and CCTV cameras can be transformed into production-grade, privacy-preserving smart biometric vision nodes using standard edge PCs. By uniting distant-CCTV edge detection, Gate Detection Zone cropping, 5-point landmark alignment, pose-aware multi-object tracking, a four-layer anti-spoofing gate, selective Conv-only INT8 local recognition, and parallel AWS cloud face recognition with live Dual Shadow Benchmarking, the platform overcomes the accuracy, latency, spoofing, and cost barriers that limit both cloud-only and uncalibrated edge deployments.

Future work includes publishing large-scale longitudinal Dual Shadow Benchmark datasets across diverse multi-camera campus deployments, incorporating lightweight edge thermal/IR fusion for zero-light perimeter cameras, and extending the smart-IP-camera node architecture with privacy-preserving crowd density and safety-gear (PPE) analytics.

\bibliographystyle{IEEEtran}
\bibliography{references}

\end{document}